\documentclass[letterpaper]{article}
\usepackage[preprint]{aaai2027}
\usepackage[hyphens]{url}
\usepackage{graphicx}
\usepackage{natbib}
\usepackage{caption}
\usepackage{amsmath}
\usepackage{amssymb}
\usepackage{multirow}
\usepackage{booktabs}
\title{PanoGS-SLAM: Globally Consistent 3D Gaussian SLAM for Panoramic Streams}
\author{
    Boyang Lan\textsuperscript{\rm 1}, Wenhao Zhang\textsuperscript{\rm 1}, Lai Jiang\textsuperscript{\rm 1,2}\protect\thanks{Corresponding authors.}, Yichen Guo\textsuperscript{\rm 1}\protect\footnotemark[1], Fei Li\textsuperscript{\rm 1},\\
    Sixuan Dong\textsuperscript{\rm 1}, Yufeng Wang\textsuperscript{\rm 1}, Mai Xu\textsuperscript{\rm 1}
}
\affiliations{
    \textsuperscript{\rm 1}Beihang University, Beijing, China\\
    \textsuperscript{\rm 2}State Key Laboratory of Virtual Reality Technology and Systems, Beihang University, Beijing, China\\
    \{boyang\_lan, jianglai.china, gyc970930\}@buaa.edu.cn
}

\begin{document}

\maketitle

\begin{abstract}
Panoramic 3D Gaussian Splatting (3DGS) SLAM combines $360^\circ$ environmental perception with high-quality Gaussian map reconstruction, supporting robotics and autonomous navigation. However, existing 3DGS-SLAM methods formulate geometric constraints under the pinhole camera model and fail to capture the spherical camera geometry of panoramic images. Directly transferring them to panoramic inputs causes pose and geometry errors that accumulate over long sequences, leading to severe pose and scale drift.
To address these challenges, we present PanoGS-SLAM for camera pose estimation and globally consistent Gaussian map reconstruction from unposed panoramic streams. Given overlapping $360^\circ$ image windows, the panoramic recurrent frontend combines feed-forward initialization and recurrent rendering feedback for efficient local submap refinement. To capture spherical camera geometry, a spherical bundle adjustment is developed to minimize tangent-space residuals on the viewing sphere, preventing spherically varying distortions from degrading intra-window pose and geometry. To limit pose and scale drift over long sequences, the backend registers local submaps to the global map and propagates corrections to camera poses and Gaussians through a global $\mathrm{Sim}(3)$ factor graph.
Experiments on synthetic and real-world indoor and outdoor benchmarks demonstrate accurate camera tracking and high-quality novel-view synthesis.
\end{abstract}

\begin{links}
    \link{Project Page}{https://willlan.github.io/PanoGS-SLAM/}
\end{links}

\section{Introduction}

Visual simultaneous localization and mapping (SLAM) has attracted extensive research attention and demonstrated significant practical value in robotics, autonomous navigation, and augmented/virtual reality, as it estimates camera motion while incrementally constructing a persistent 3D map from an image stream.
With the continuous advancement of SLAM toward more comprehensive environmental perception, panoramic images have emerged as a critical future trend in SLAM, as their complete 360\textdegree~field of view captures substantially more surrounding structure than perspective images. However, unlike perspective images that follow the well-established pinhole camera model, panoramic images adhere to spherical camera geometry, which fundamentally complicates pose estimation, dense correspondence establishment, and consistent map construction. Thus, it is essential to develop a new SLAM framework specifically designed for panoramic imaging.

\begin{figure}[t]
    \centering
    \includegraphics[width=\linewidth]{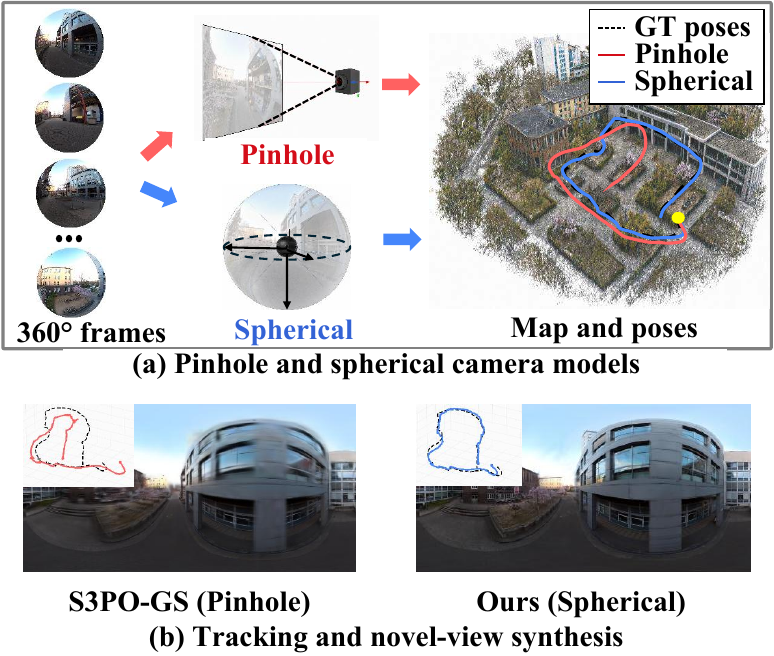}
    \caption{Comparisons between pinhole and spherical camera models for panoramic 3DGS-SLAM. (a) Panoramic image tracking and Gaussian map construction using pinhole and spherical camera models. (b) Full-system comparison of S3PO-GS and PanoGS-SLAM in tracking and novel-view synthesis.}
    \label{fig:teaser}
\end{figure}

Most recently, 3D Gaussian Splatting (3DGS) has enabled high-fidelity mapping with efficient differentiable rendering~\cite{kerbl20233dgs}, driving substantial progress in 3DGS-SLAM for perspective images. However, existing perspective 3DGS-SLAM methods integrate differentiable Gaussian rendering with dense tracking, pose optimization, or geometric frontends to estimate camera trajectories and construct Gaussian maps~\cite{keetha2024splatam,yan2024gsslam,cheng2025s3pogs}. Although their designs differ, all these 3DGS-SLAM methods formulate geometric constraints under the pinhole camera model and fail to capture the spherical geometry of panoramic images. As a result, directly transferring these methods to panoramic inputs introduces substantial errors in pose and geometry estimation. As illustrated in Fig.~\ref{fig:teaser}, such errors gradually accumulate over long sequences, causing severe pose and scale drift and ultimately yielding a globally inconsistent Gaussian map. Therefore, the core challenge of panoramic 3DGS-SLAM is to formulate spherical camera constraints that enable accurate pose estimation and map construction while preserving global consistency.

To address this challenge, we propose PanoGS-SLAM for camera pose estimation and globally consistent Gaussian map reconstruction from an unposed panoramic image stream. Specifically, given overlapping $360^\circ$ image windows as input, PanoGS-SLAM comprises a panoramic recurrent frontend for intra-window pose and geometry refinement and a globally consistent backend for across-window consistency optimization.
To efficiently construct each local submap, the frontend uses feed-forward prediction for initialization and recurrent rendering feedback for refinement, reducing the need for extensive scene-specific optimization. To prevent spherically varying distortions from degrading local pose and geometry estimates, a spherical bundle adjustment (BA) is introduced between these stages to minimize tangent-space residuals on the viewing sphere and refine the local geometry in the spherical domain.
Based on these locally refined estimates, the backend registers each local submap to the global map using depths rendered from overlapping views. Verified cross-window correspondences constrain an incremental $\mathrm{Sim}(3)$ factor graph. The backend propagates the resulting pose and scale corrections to both the camera trajectory and the Gaussian map to reduce accumulated drift over long sequences.
Extensive experiments on synthetic and real-world indoor and outdoor panoramic benchmarks demonstrate accurate camera tracking and high-quality Gaussian map reconstruction.

Our main contributions are summarized as follows:
\begin{itemize}
    \item We present PanoGS-SLAM, a framework for camera pose estimation and globally consistent Gaussian map reconstruction from unposed panoramic streams.

    \item We develop a panoramic recurrent frontend that combines feed-forward initialization, spherical BA, and recurrent rendering feedback for efficient and accurate intra-window reconstruction.

    \item We design a globally consistent backend that registers local submaps to the global Gaussian map using rendered depths and jointly optimizes $\mathrm{Sim}(3)$ window anchors to suppress long-term pose and scale drift.
\end{itemize}

\section{Related Work}

\subsection{Perspective 3DGS-SLAM}

Recently, 3DGS has emerged as an effective map representation for dense visual SLAM.
Early systems primarily couple camera tracking and Gaussian mapping through differentiable rendering via joint pose-map optimization~\cite{keetha2024splatam,yan2024gsslam,matsuki2024gaussianslam}.
Subsequent methods address geometric accuracy and long-term consistency through geometry-aware tracking~\cite{sandstrom2025splat}, scale-consistent mapping~\cite{cheng2025s3pogs}, or loop-closure-based global pose optimization~\cite{zhu2025loopsplat,yugay2025magicslam}. Among them, S3PO-GS aligns pretrained pointmap priors with the Gaussian map to mitigate monocular scale drift, whereas LoopSplat registers Gaussian submaps to establish loop constraints for pose-graph optimization. More recent systems further combine geometric priors provided by 3D foundation models with online refinement~\cite{li2026artdeco,zhang2026flashmono}. For instance, ARTDECO employs 3D foundation models for pose and point-map prediction, whereas Flash-Mono recurrently predicts camera poses and Gaussian surfels while supporting global $\mathrm{Sim}(3)$ optimization. However, their geometric models and rendering pipelines are designed for perspective images and require adaptation to handle panoramic imagery under a spherical camera model.

\subsection{Panoramic 3DGS}

Recently, several methods have extended 3DGS to panoramic scene reconstruction. Early methods primarily adapt Gaussian projection and scene optimization to spherical cameras through tangent-plane projection~\cite{odgs2024}, direct equirectangular rasterization~\cite{li2025omnigs}, or geometry-aware priors~\cite{bai2025_360gs,huang2025scomnigs}. Subsequent methods address scene-specific optimization costs by learning generalizable panoramic reconstruction through spherical cost volumes~\cite{chen2025splatter360}, distortion-aware representations~\cite{lee2025omnisplat}, or horizontal periodicity modeling~\cite{ren2025panosplatt3r}. Among them, Splatter-360 constructs spherical cost volumes for wide-baseline geometry estimation, whereas OmniSplat adapts pretrained perspective models to panoramic inputs through a distortion-aware representation. More recently, PFGS360 incrementally estimates camera poses and optimizes a Gaussian scene representation from an unposed panoramic image stream~\cite{zhuang2026pfgs360}. Despite this progress, panoramic 3DGS methods remain constrained by scene-specific iterative optimization or small, fixed input sets. Consequently, maintaining accurate pose and geometry estimates under spherical camera constraints, together with a globally consistent Gaussian map, remains challenging over long panoramic sequences.

PanoVGGT~\cite{guo2026panovggt} and Selfi~\cite{deng2026selfi} estimate scene geometry from sets of input views. PanoGS-SLAM combines local spherical BA with similarity registration and global $\mathrm{Sim}(3)$ factor graph optimization. ODGS-SLAM~\cite{spiss2026odgsslam} supports ERP tracking and Gaussian mapping, and IM360~\cite{jung2025im360} incorporates spherical BA into indoor structure from motion.

\section{Method}
\label{sec:method}

\begin{figure*}[t]
    \centering
    \includegraphics[width=\linewidth]{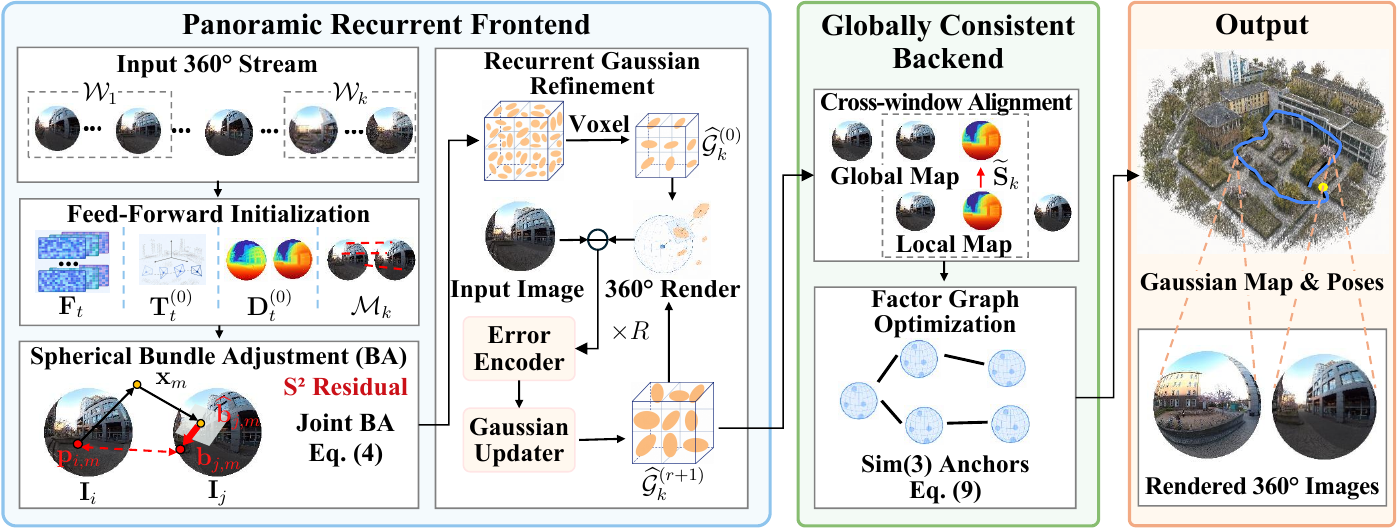}
    \caption{Overview of PanoGS-SLAM. Within each window, the frontend jointly refines camera poses and depths via spherical BA in Eq.~\eqref{eq:s2_residual}, then updates Gaussians using rendering feedback. The backend registers local submaps to the global map and optimizes $\mathrm{Sim}(3)$ anchors to correct the trajectory and the map. Equation~\eqref{eq:global_factor_graph} gives the window-level formulation.}
    \label{fig:framework}
\end{figure*}

\subsection{Framework Overview}

Given an unposed panoramic image stream
$\mathcal{I}=\{\mathbf{I}_t\in\mathbb{R}^{H\times W\times 3}\}_{t=1}^{T}$,
PanoGS-SLAM estimates the camera-to-world trajectory
$\mathcal{T}=\{\mathbf{T}_t\in\mathrm{SE}(3)\}_{t=1}^{T}$
and constructs a globally consistent 3D Gaussian map $\mathcal{G}$.
As shown in Fig.~\ref{fig:framework}, to achieve accurate spherical geometry and consistent reconstruction over long sequences, PanoGS-SLAM partitions the input stream into overlapping local windows and employs a Panoramic Recurrent Frontend for local pose and geometry refinement and a Globally Consistent Backend for cross-window global optimization.

\begin{itemize}
    \item \textbf{Frontend.}
    For each local window $\mathcal{W}_k$, the frontend predicts initial camera poses $\mathbf{T}_t^{(0)}$, depth maps $\mathbf{D}_t^{(0)}$, and pixel-aligned Gaussians $\mathcal{G}_t^{(0)}$. It establishes cross-view correspondences $\mathcal{M}_k$ for spherical BA, which minimizes tangent-space residuals on $\mathbb{S}^{2}$ to jointly refine local poses, matched-point depths, and per-frame depth scales. Finally, recurrent Gaussian refinement improves the compact voxel Gaussians through a fixed number of rendering-feedback updates, producing the refined local submap
    $\mathcal{G}_k=\widehat{\mathcal{G}}_k^{(R)}$.

    \item \textbf{Backend.}
    Given the refined poses $\widehat{\mathcal{T}}_k$ and Gaussian submap $\mathcal{G}_k$, cross-window alignment uses the overlapping frames $\mathcal{O}_k$ to estimate a local-to-global similarity transformation
    $\widetilde{\mathbf{S}}_k\in\mathrm{Sim}(3)$.
    This transformation yields the aligned poses
    $\widetilde{\mathcal{T}}_k
    =\widetilde{\mathbf{S}}_k\circ\widehat{\mathcal{T}}_k$
    and aligns the local submap for fusion into $\mathcal{G}$. The window similarity transforms initialize the anchors of an incremental factor graph. At the window level, verified cross-window correspondences provide spherical reprojection and log-depth constraints. The optimized anchors propagate pose and scale corrections to the associated frames and Gaussians.

\end{itemize}

\subsection{Panoramic Recurrent Frontend}

For each local window $\mathcal{W}_k$, the frontend estimates camera poses and constructs a compact Gaussian submap by combining feed-forward initialization for efficient local prediction, spherical BA for spherical geometry correction, and recurrent Gaussian refinement for rendering-feedback-based map enhancement, as detailed below.

\subsubsection{Feed-Forward Initialization.}

For frame $t$ in local window $\mathcal{W}_k$, the frozen feed-forward model~\cite{guo2026panovggt} first predicts an initial camera pose $\mathbf{T}_t^{(0)}$, a depth map $\mathbf{D}_t^{(0)}$, and four levels of multi-view features.
In the dense formulation, a lightweight spherical decoder fuses these features using circular padding along longitude and replication padding along latitude, producing the multi-scale feature $\mathbf{F}_t\in\mathbb{R}^{H\times W\times 24}$.
Subsequently, the transformer-based Gaussian head $\mathrm{DPT}_{\mathrm{G}}$ and matching head $\mathrm{DPT}_{\mathrm{M}}$ generate an initial pixel-aligned Gaussian set and normalized matching descriptors, respectively:
\begin{equation}
\begin{aligned}
    \mathcal{G}_t^{(0)}
    &=
    \operatorname{DPT}_{\mathrm{G}}
    (\mathbf{I}_t,\mathbf{D}_t^{(0)},
     \mathbf{F}_t,\mathbf{T}_t^{(0)}), \\
    \mathbf{Z}_t
    &=
    \operatorname{norm}
    \bigl(\operatorname{DPT}_{\mathrm{M}}(\mathbf{F}_t)\bigr).
\end{aligned}
\label{eq:frontend_initialization}
\end{equation}
Here, $\mathcal{G}_t^{(0)}$ contains the predicted Gaussian attributes, while the Gaussian centers are constructed according to the predicted poses and depths.
Matching $\mathbf{Z}_t$ across views yields $\mathcal{M}_k$~\cite{deng2026selfi}. When BA uses sparse tracks, the Gaussian head can extract backbone features independently.

\subsubsection{Spherical Bundle Adjustment (BA).}

The initial camera poses $\mathcal{T}_k$ place all frames in window $k$ in a common 3D coordinate system.
Then, spherical BA jointly refines the poses, matched-point depths, and per-frame depth scales from cross-view correspondences. Let $\mathbf{p}_{i,m}$ and $\mathbf{p}_{j,m}$ be the observations of track $m$ in its reference frame $i$ and target frame $j$. With the current radial depth $d_m$ in the reference view and current poses $\mathbf{T}_i,\mathbf{T}_j$, we compute
\begin{equation}
\begin{aligned}
    \mathbf{x}_m
    &=
    \pi^{-1}
    \left(
        \mathbf{p}_{i,m},
        d_m;
        \mathbf{T}_i
    \right), \\
    \widehat{\mathbf{b}}_{j,m}
    &=
    \pi
    \left(
        \mathbf{x}_m;
        \mathbf{T}_j
    \right),
\end{aligned}
\label{eq:panoramic_reprojection}
\end{equation}
Here, $\pi^{-1}$ lifts a pixel through its unit ray and the given depth, and $\pi$ returns a unit bearing on the target viewing sphere.

For target pixel $\mathbf{p}_{j,m}$, we measure the residual in the tangent plane at its unit bearing $\mathbf{b}_{j,m}$ on $\mathbb{S}^{2}$:
\begin{equation}
    \mathbf{r}_{\mathrm{sph}}^{i,j,m}
    =
    \operatorname{Log}_{\mathbf{b}_{j,m}}
    \left(\widehat{\mathbf{b}}_{j,m}\right)
    \in \mathbb{R}^{2},
\label{eq:spherical_log_residual}
\end{equation}
where $\operatorname{Log}$ denotes the Riemannian logarithm map, whose output is represented in an orthonormal basis of the tangent plane at $\mathbf{b}_{j,m}$. The norm $\lVert\mathbf{r}_{\mathrm{sph}}^{i,j,m}\rVert_2$ equals the geodesic distance between $\mathbf{b}_{j,m}$ and $\widehat{\mathbf{b}}_{j,m}$ on $\mathbb{S}^{2}$, thereby directly measuring their separation on the sphere.

Let $\Theta_k=(\mathcal{T}_k,\mathcal{D}_k,\mathcal{A}_k)$ collect the camera poses, matched-point depths $\mathcal{D}_k=\{d_m\}$, and positive per-frame depth scales $\mathcal{A}_k=\{a_i\}$. We use Levenberg--Marquardt~\cite{levenberg1944method,marquardt1963algorithm} to solve
\begin{equation}
    \widehat{\Theta}_k = \operatorname*{arg\,min}_{\Theta_k}
    \Bigl[\sum_{\mathcal{M}_k}
    w_{ijm}\rho\!\left(\|\mathbf{r}_{\mathrm{sph}}^{i,j,m}\|_2\right)
    + \mathcal{R}_{\mathrm{depth}}\Bigr].
\label{eq:s2_residual}
\end{equation}
The sum runs over matches $(i,j,m)\in\mathcal{M}_k$, with confidence $w_{ijm}$ and robust loss $\rho$. The depth term $\mathcal{R}_{\mathrm{depth}}$ penalizes log-depth discrepancies between the current radial depth of a point in frame $i$ and its scaled prediction $a_i d^{(0)}_{i,m}$, using observations with valid predicted depths. Residuals are evaluated at the current estimates at every iteration. The first camera pose and depth scale fix the window gauge. Extending Eq.~\eqref{eq:s2_residual} to refine reference bearings adds two tangent-plane parameters per track.

\subsubsection{Recurrent Gaussian Refinement.}

Conventional 3DGS reconstruction relies on extensive scene-specific photometric optimization, which imposes substantial computational overhead on SLAM.
To improve reconstruction efficiency, we instead introduce a recurrent refiner that learns to update Gaussian parameters directly from rendering feedback. ReSplat~\cite{xu2026resplat} likewise uses rendering feedback for recurrent Gaussian updates. Here, voxel aggregation uses the poses refined by spherical BA and reduces redundancy across overlapping panoramic views.
Specifically, the pixel-aligned Gaussians with the optimized poses $\widehat{\mathcal{T}}_k$ are first aggregated into compact voxel Gaussians $\widehat{\mathcal{G}}_k^{(0)}=\{\mathbf{g}_{k,n}^{(0)}\}_{n=1}^{N_k}$, reducing redundant primitives.
At iteration $r$, the current Gaussians are rendered via $\operatorname{Render}_{\mathrm{pano}}$ from each refined local camera pose. An error encoder $\operatorname{Enc}_{\mathrm{err}}$ then compares the rendering with the corresponding input frame $\mathbf{I}_t$:
\begin{equation}
\begin{aligned}
    \widetilde{\mathbf{I}}_t^{(r)}
    &=
    \operatorname{Render}_{\mathrm{pano}}
    \left(
        \widehat{\mathcal{G}}_k^{(r)},
        \widehat{\mathbf{T}}_t
    \right), \\
    \mathbf{E}_t^{(r)}
    &=
    \operatorname{Enc}_{\mathrm{err}}
\left(
    \widetilde{\mathbf{I}}_t^{(r)}
    -
    \mathbf{I}_t
\right),
\end{aligned}
\label{eq:rendering_feedback}
\end{equation}
where $\widetilde{\mathbf{I}}_t^{(r)}$ is the image rendered from $\widehat{\mathcal{G}}_k^{(r)}$ at pose $\widehat{\mathbf{T}}_t$ and $\mathbf{E}_t^{(r)}\in\mathbb{R}^{H_f\times W_f\times C_e}$ is the error feature map with spatial resolution $H_f\times W_f$ and $C_e$ channels. We sample features at the projections of each Gaussian and aggregate them across views into $\mathbf{e}_{k,n}^{(r)}\in\mathbb{R}^{C_e}$. We use the mean of the sampled features as the basic feedback signal. Aggregation can account for visibility. Geometric cues and photometric gradient statistics can supplement the aggregated feedback before the recurrent update. We initialize the $C_h$-dimensional recurrent state $\mathbf{h}_{k,n}^{(0)}\in\mathbb{R}^{C_h}$ by encoding the mean of features sampled from $\mathbf{F}_v$ at the same projections. A shared updater then refines each Gaussian and its recurrent state:
\begin{equation}
    \left(
        \widehat{\mathbf{g}}_{k,n}^{(r+1)},
        \mathbf{h}_{k,n}^{(r+1)}
    \right)
    =
    \operatorname{Updater}_{\mathrm{G}}
    \left(
        \mathbf{e}_{k,n}^{(r)},
        \mathbf{h}_{k,n}^{(r)}
    \right).
\label{eq:recurrent_gaussian_update}
\end{equation}
The updated Gaussian set $\widehat{\mathcal{G}}_k^{(r+1)}$ then serves as the input to the next rendering-feedback iteration and the recurrent state propagates information from previous iterations to guide subsequent Gaussian updates. After $R$ iterations, the frontend outputs the refined compact Gaussian submap $\mathcal{G}_k=\widehat{\mathcal{G}}_k^{(R)}$.

\subsection{Globally Consistent Backend}

Given the refined pose set $\widehat{\mathcal{T}}_k$ and Gaussian submap $\mathcal{G}_k$ for each local window $\mathcal{W}_k$, the backend enforces global consistency in two stages. Cross-window alignment estimates a similarity transformation from rendered depths and registers the local submap to the global map. The backend then optimizes a global $\mathrm{Sim}(3)$ factor graph to correct accumulated pose and scale drift.

\subsubsection{Cross-window Alignment.}

To integrate each local submap into the global coordinate system, we leverage geometric information from rendered depth maps to refine the global alignment of camera poses across consecutive windows.
For each overlapping frame $\mathbf{I}_t\in \mathcal{W}_k\cap\mathcal{W}_{k-1}$, we render a global depth map $\mathbf{D}^{\mathrm{g}}_t$ from the current global Gaussian map $\mathcal{G}$ with the global pose $\mathbf{T}^{\mathrm{g}}_t$, as well as a local depth map $\widehat{\mathbf{D}}_{k,t}$ from the refined Gaussian submap $\mathcal{G}_k$ with the local pose $\widehat{\mathbf{T}}_t$.
Using spherical Fibonacci sampling, we uniformly sample shared spherical directions with valid depths in both maps and then back-project the corresponding depths into their respective coordinate systems, yielding 3D point pairs
$\{(\mathbf{x}^{\mathrm{g}}_{t,n},\widehat{\mathbf{x}}_{k,t,n})\}_{n=1}^{N_t}$.
Based on these paired points, the cross-window consistency can be optimized through the following local-to-global similarity transformation:
\begin{equation}
    \widetilde{\mathbf{S}}_k
    =
    \operatorname*{arg\,min}_{\mathbf{S}_k\in\mathrm{Sim}(3)}
    \sum_{t\in\mathcal{W}_k\cap\mathcal{W}_{k-1}}
    \sum_{n=1}^{N_t}
    \left\|
        \mathbf{x}^{\mathrm{g}}_{t,n}
        -
        \mathbf{S}_k
        \odot
        \widehat{\mathbf{x}}_{k,t,n}
    \right\|_2^2.
\label{eq:global_map_alignment}
\end{equation}
The refined local poses and Gaussian submap are jointly transformed into the global coordinate system using the estimated similarity transformation:
\begin{equation}
\begin{aligned}
    \widetilde{\mathcal{T}}_k
    =
    \widetilde{\mathbf{S}}_k
    \circ
    \widehat{\mathcal{T}}_k, ~~
    \widetilde{\mathcal{G}}_k
    =
    \widetilde{\mathbf{S}}_k
    \circ
    \mathcal{G}_k .
\end{aligned}
\label{eq:aligned_pose_submap}
\end{equation}
The aligned Gaussian submap $\widetilde{\mathcal{G}}_k$ is then fused into the global Gaussian map $\mathcal{G}$.

\begin{figure*}[!t]
    \centering
    \includegraphics[width=0.905\linewidth]{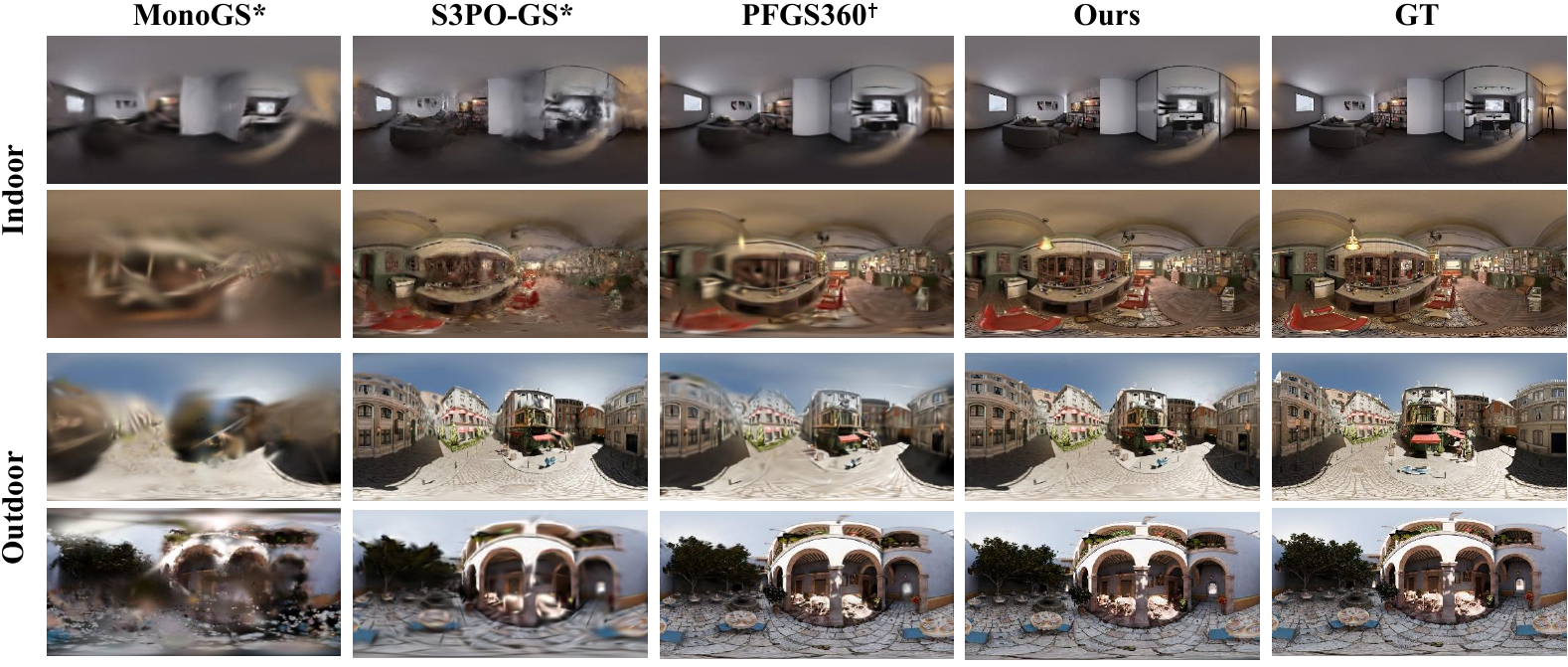}
    \caption{Qualitative comparison of panoramic novel-view synthesis on OB3D.}
    \label{fig:qualitative_ob3d}
\end{figure*}

\begin{table*}[!t]
\centering
\setlength{\tabcolsep}{2.6pt}
{\small
\begin{tabular}{@{}lccccc|ccccc@{}}
    \toprule
    \multirow{2}{*}{Method}
    & \multicolumn{5}{c|}{Indoor}
    & \multicolumn{5}{c}{Outdoor} \\
    \cmidrule(lr){2-6}\cmidrule(lr){7-11}

    & ATE$\downarrow$
    & $\mathrm{PSNR}\uparrow$
    & $\mathrm{SSIM}\uparrow$
    & $\mathrm{LPIPS}\downarrow$
    & $\mathrm{WS\text{-}PSNR}\uparrow$
    & ATE$\downarrow$
    & $\mathrm{PSNR}\uparrow$
    & $\mathrm{SSIM}\uparrow$
    & $\mathrm{LPIPS}\downarrow$
    & $\mathrm{WS\text{-}PSNR}\uparrow$ \\
    \midrule

    MonoGS$^*$~\cite{matsuki2024gaussianslam}
    & 1.37 & 19.90 & 0.607 & 0.551 & 18.93
    & 2.38 & 16.94 & 0.562 & 0.613 & 15.84 \\

    S3PO-GS$^*$~\cite{cheng2025s3pogs}
    & 0.32 & 23.11 & 0.694 & 0.388 & 22.62
    & 0.43 & 21.02 & 0.648 & 0.452 & 20.39 \\

    LongSplat$^*$~\cite{lin2025longsplat}
    & 0.49 & 23.05 & 0.728 & 0.269 & 22.49
    & 0.65 & 21.23 & 0.689
    & 0.322 & 20.61 \\

    ARTDECO$^*$~\cite{li2026artdeco}
    & 1.09 & 21.45 & 0.669 & 0.418 & 20.27
    & 1.48 & 19.21 & 0.617 & 0.493 & 17.94 \\

    PFGS360$^\dagger$~\cite{zhuang2026pfgs360}
    & \underline{0.23} & \underline{27.46}  &\underline{0.805}  &\underline{0.176}  & \underline{27.13}
    &\underline{0.42}  & \underline{25.26} &\underline{0.732}  &\underline{0.239}  & \underline{25.19} \\
    \midrule

    \textbf{PanoGS-SLAM (Ours)}
    & \textbf{0.21} & \textbf{28.31} & \textbf{0.828}
    & \textbf{0.122} & \textbf{27.67}
    & \textbf{0.29} & \textbf{26.34} & \textbf{0.790}
    & \textbf{0.164} & \textbf{25.56} \\
    \bottomrule
\end{tabular}%
}
\caption{OB3D results. $^*$ Panoramic adaptation. $^\dagger$ Sequential output before post-optimization.}
\label{tab:main_results_ob3d}
\end{table*}

\subsubsection{Global Factor Graph Optimization}

Although spherical BA enforces geometric consistency within each local window, residual errors may accumulate as windows are integrated. In the global factor graph, each anchor maps a local coordinate frame to the global frame. This local frame can be associated with a single window or shared by a group of neighboring windows. In the latter case, the same similarity transform applies to all camera poses and Gaussians in the group. In the window-level formulation, we assign each window its own anchor $\mathbf{S}_k=(s_k,\mathbf{R}_k,\mathbf{t}_k)\in\operatorname{Sim}(3)$, initialized by global-map registration in Eq.~\eqref{eq:global_map_alignment}. Verified correspondences form cross-window factors, including loop constraints.

For a match $e=(i,j,m)$ from window $i$ to window $j$, $\mathbf{x}_{i,m}$ denotes the source point in window $i$, and $\mathbf{C}_{j,m}$ maps its matched target camera to window $j$. The predicted target-camera point is $\mathbf{y}_e=\mathbf{C}_{j,m}^{-1}(\mathbf{S}_j^{-1}(\mathbf{S}_i(\mathbf{x}_{i,m})))$. Its direction yields the spherical residual $\mathbf{r}_{\mathrm{sph}}^e$ of Eq.~\eqref{eq:spherical_log_residual}. Its radial depth $\widehat d_e=\|\mathbf{y}_e\|_2$ is compared with the matched target depth $d_e$ in the same camera coordinates. We optimize the anchors $\mathcal{S}=\{\mathbf{S}_k\}_{k=1}^K$ as follows:
\begin{equation}
    \widehat{\mathcal{S}}
    =\operatorname*{arg\,min}_{\mathcal{S}}
    \sum_{e\in\mathcal{M}_{\mathrm{g}}}
    \left(\|\mathbf{r}_{\mathrm{sph}}^e\|_2^2
    +\lambda_{\mathrm{g}}\log^2(\widehat d_e/d_e)\right).
\label{eq:global_factor_graph}
\end{equation}
Here, $\mathcal{M}_{\mathrm{g}}$ is the set of cross-window matches and $\lambda_{\mathrm{g}}$ balances the depth and directional terms. The depth ratio constrains relative window scales through $\mathbf{S}_j^{-1}\mathbf{S}_i$. We fix a reference anchor and use verified loop constraints to correct accumulated drift.

The optimized anchor propagates to its frames through their fixed intra-window poses. The correction $\Delta\mathbf{S}_k=\widehat{\mathbf{S}}_k\circ\mathbf{S}_k^{-1}$ also updates the associated fused Gaussians. For $\Delta\mathbf{S}_k=(\Delta s,\Delta\mathbf{R},\Delta\mathbf{t})$, we update the center $\mu$, orientation matrix $\mathbf{Q}$, and covariance $\mathbf{\Sigma}$ to $\Delta s\Delta\mathbf{R}\mu+\Delta\mathbf{t}$, $\Delta\mathbf{R}\mathbf{Q}$, and $\Delta s^2\Delta\mathbf{R}\mathbf{\Sigma}\Delta\mathbf{R}^{\top}$, respectively. The map and trajectory thus receive the same correction without re-fusing the submaps.

After alignment, online photometric optimization can further refine camera poses and Gaussian parameters over recent windows.

\section{Experiments}

\subsection{Implementation and Experiment Setup}
\label{sec: Implementation and Experiment Setup}

\subsubsection{Datasets.}
We evaluate PanoGS-SLAM on the synthetic OB3D~\cite{ito2025ob3d} and real-world RaR~\cite{li2025spags} datasets. OB3D contains 12 indoor and outdoor scenes, each providing two 100-frame panoramic sequences following egocentric and non-egocentric trajectories. RaR contains ten aerial scenes captured by a drone, comprising five roaming and five object-centered sequences with 86--546 synchronized panoramic and perspective images per scene.

\subsubsection{Metrics.}
For panoramic novel-view synthesis, we use temporally sampled frames as input and reserve the remaining frames for evaluation. We report $\mathrm{PSNR}$, $\mathrm{SSIM}$, $\mathrm{LPIPS}$, and weighted-to-spherically-uniform PSNR ($\mathrm{WS\text{-}PSNR}$)~\cite{sun2017weighted}. For camera tracking, we report $\mathrm{ATE}_{\mathrm{RMSE}}$ after global $\operatorname{Sim}(3)$ alignment.

\begin{figure*}[!ht]
    \centering
    \includegraphics[width=0.97\linewidth]{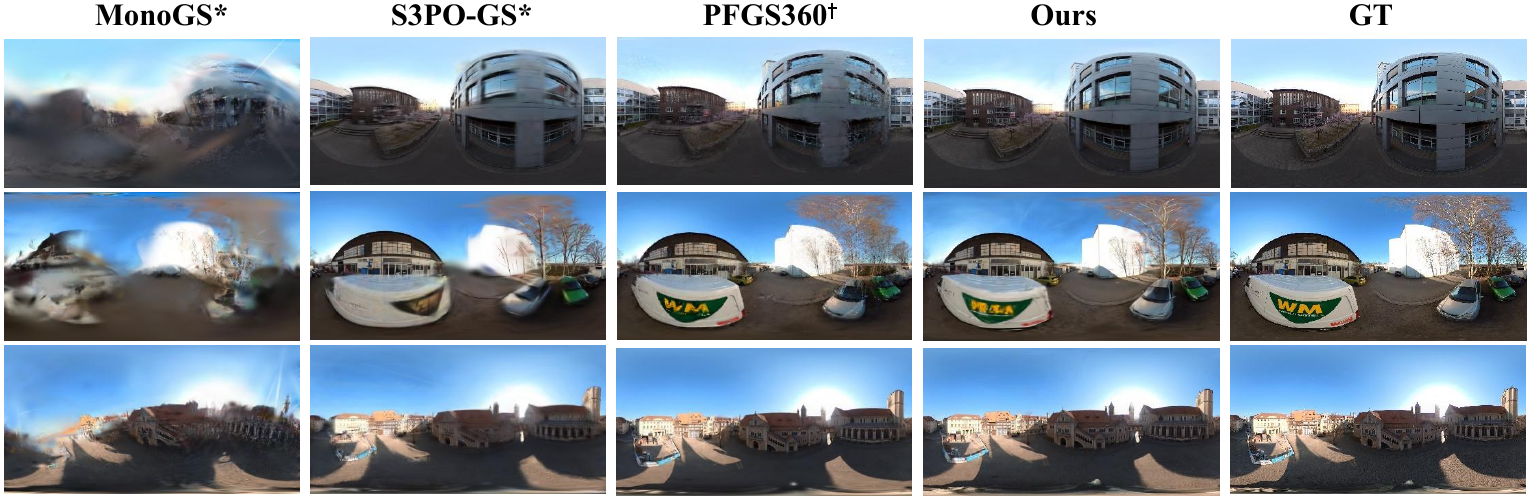}
    \caption{Qualitative comparison of panoramic novel-view synthesis on RaR.}
    \label{fig:qualitative_rar}
\end{figure*}

\subsubsection{Baseline Methods.}
We compare PanoGS-SLAM with four representative perspective 3DGS-SLAM methods: MonoGS~\cite{matsuki2024gaussianslam}, S3PO-GS~\cite{cheng2025s3pogs}, LongSplat~\cite{lin2025longsplat}, and ARTDECO~\cite{li2026artdeco}, together with
the panoramic reconstruction baseline PFGS360~\cite{zhuang2026pfgs360}. MonoGS uses ERP projection, S3PO-GS and LongSplat lift MASt3R cube-face correspondences to spherical rays, and ARTDECO uses a six-face rig. Their results therefore correspond to our panoramic adaptations rather than to the unmodified official systems. We evaluate PFGS360 after sequential reconstruction, before scene-specific post-optimization.

\subsubsection{Implementation Details.}
We implement PanoGS-SLAM in PyTorch 2.11.0 and conduct all experiments on a single NVIDIA GeForce RTX 5090 GPU. All panoramic images are resized to $504\times1008$ pixels, and the recurrent voxel-anchor refiner performs three refinement iterations. All compared methods use the same input/evaluation split and image resolution. We use windows of four frames with a stride of two.

\begin{table}[!t]
\centering
\setlength{\tabcolsep}{1.0pt}
{\small
\begin{tabular}{@{}lccccc@{}}
    \toprule
    Method
    & ATE$\downarrow$
    & $\mathrm{PSNR}\uparrow$
    & $\mathrm{SSIM}\uparrow$
    & $\mathrm{LPIPS}\downarrow$
    & $\mathrm{WS\text{-}PSNR}\uparrow$ \\
    \midrule

    MonoGS$^*$
    & 29.61 & 16.35 & 0.507 & 0.472 & 15.72 \\

    S3PO-GS$^*$
    & \underline{9.96}
    & 22.15
    & \underline{0.689}
    & \underline{0.319}
    & 21.38 \\

    LongSplat$^*$
    & 11.61 & 21.47 & 0.664 & 0.356 & 20.44 \\

    ARTDECO$^*$
    & 12.71 & 20.40 & 0.653 & 0.348 & 19.49 \\

    PFGS360$^\dagger$
    &10.52  & \underline{22.32} &0.632  &0.339  & \underline{21.46}  \\
    \midrule

    \textbf{PanoGS-SLAM}
    & \textbf{7.60}
    & \textbf{24.80}
    & \textbf{0.785}
    & \textbf{0.204}
    & \textbf{23.76} \\
    \bottomrule
\end{tabular}%
}
\caption{RaR results. Notation follows Table~\ref{tab:main_results_ob3d}.}
\label{tab:main_results_rar}
\end{table}

\subsection{Experiment Results}

\subsubsection{Novel-View Synthesis Results}

For each method, novel views are obtained by rendering the reconstructed Gaussian map at the evaluation camera poses. As reported in Table~\ref{tab:main_results_ob3d}, PanoGS-SLAM ranks first across all rendering metrics on both the indoor and outdoor subsets of OB3D. Compared with the second-best method, it improves WS-PSNR by at least 0.37~dB, indicating improved reconstruction quality under spherical area weighting. It further improves PSNR by at least 0.85~dB and SSIM by at least 0.023, while reducing LPIPS by at least 30.7\%. On the real-world RaR dataset, Table~\ref{tab:main_results_rar} shows that our method surpasses the second-best results by at least 2.30~dB across the PSNR-based metrics and by at least 0.096 in SSIM, while reducing LPIPS by at least 36.1\%.

For visual results, Figs.~\ref{fig:qualitative_ob3d} and~\ref{fig:qualitative_rar} further confirm the quantitative improvements on OB3D and RaR datasets. For instance, on OB3D, PanoGS-SLAM better preserves sharp boundaries and fine structures, including shelves, arches, and facade details, whereas competing methods suffer from blurred edges, geometric distortions, and fragmented appearances. On the real-world RaR dataset, our method reconstructs building contours, foreground boundaries and vegetation with higher fidelity, despite challenging aerial motion and complex outdoor content.

\begin{figure*}[!ht]
    \centering
    \includegraphics[width=0.82\linewidth]{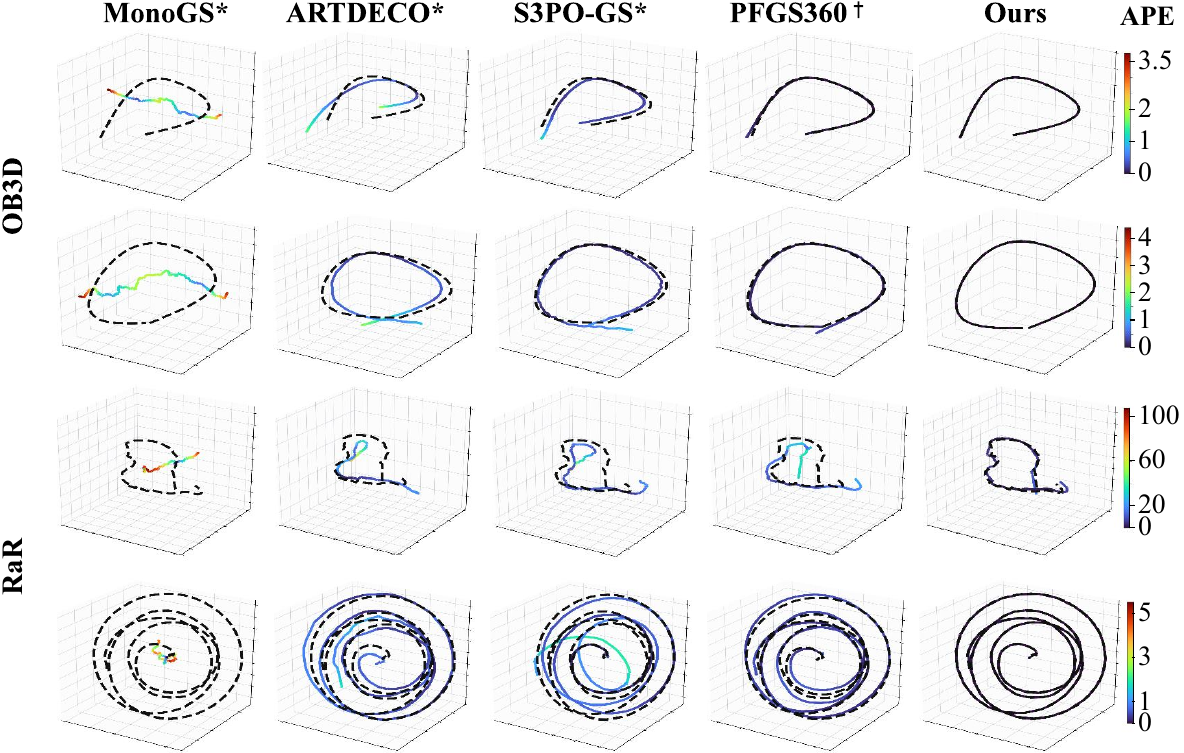}
    \caption{Camera trajectories on OB3D and RaR. Dashed black curves show the ground truth.}
    \label{fig:tracking_trajectories}
\end{figure*}

\subsubsection{Camera Tracking Results}

As illustrated in Tables~\ref{tab:main_results_ob3d} and~\ref{tab:main_results_rar}, PanoGS-SLAM achieves the lowest $\mathrm{ATE}_{\mathrm{RMSE}}$ across both OB3D subsets and RaR. Compared with the second-best method, it reduces tracking error by at least 8.7\% on OB3D. On the real-world RaR dataset, our method further reduces $\mathrm{ATE}_{\mathrm{RMSE}}$ by 23.7\%, indicating robust camera tracking under challenging aerial motion and complex outdoor environments.

For visual results, Fig.~\ref{fig:tracking_trajectories} compares representative camera trajectories. MonoGS frequently deviates from the reference or reconstructs only part of the trajectory, while ARTDECO and S3PO-GS recover more complete paths but still exhibit shape deformation and accumulated drift. In contrast, PanoGS-SLAM follows the reference trajectories more closely and better preserves their global structure, particularly along closed and repeatedly traversed paths.

\subsubsection{Runtime and Memory}

On one RTX 5090, follow-up runs took 0.94, 0.65, and 1.52~s of computation per input frame on OB3D indoor, OB3D outdoor, and RaR, respectively. Peak PyTorch GPU allocations were 12.2, 11.9, and 14.3~GB. On OB3D indoor, spherical BA, recurrent refinement, and amortized graph optimization took 247, 209, and 286~ms per four-frame window. Computation excludes data loading, logging, visualization, and offline post-optimization.

\subsection{Ablation Study}

In Table~\ref{tab:ablation_components}(a), removing local spherical BA increases $\mathrm{ATE}_{\mathrm{RMSE}}$ from $0.25$ to $0.42$
($68.0\%$) and decreases PSNR and WS-PSNR by $3.17$~dB and $3.34$~dB, respectively. This result supports the contribution of local spherical refinement.
Without recurrent Gaussian refinement,
$\mathrm{ATE}_{\mathrm{RMSE}}$ increases from $0.25$ to $0.28$
($12.0\%$), while PSNR and SSIM decrease by $2.31$~dB and
$0.065$, respectively, and LPIPS increases by $0.058$. This
degradation is consistent with the learned rendering-feedback
updates improving the local Gaussian representation after pose
refinement.

\begin{table}[t]
    \centering
    \setlength{\tabcolsep}{1.0pt}

{\small
    \begin{tabular*}{\columnwidth}{@{}l@{\extracolsep{\fill}}ccccc@{}}
        \toprule
        \multicolumn{6}{@{}l}{\textbf{(a) Component ablation on OB3D}} \\
        \midrule
        Method
        & ATE$\downarrow$
        & $\mathrm{PSNR}\uparrow$
        & $\mathrm{SSIM}\uparrow$
        & $\mathrm{LPIPS}\downarrow$
        & \shortstack{WS-\\PSNR$\uparrow$} \\
        \midrule
        w/o spherical BA
        & 0.42 & 24.16 & 0.704 & 0.315 & 23.28 \\

        No recurrent refiner
        & 0.28  & 25.02  &0.744  &0.201  &24.31  \\

        Adjacent alignment
        & 0.48  & 23.58  & 0.682  & 0.349  & 22.61  \\

        w/o Factor-Graph
        &0.31  &26.36  & 0.779 &0.181  &26.09  \\
        \midrule
        \textbf{Ours}
        &\textbf{0.25} & \textbf{27.33} & \textbf{0.809}
        & \textbf{0.143} & \textbf{26.62}  \\
        \midrule
        \multicolumn{6}{@{}l}{\textbf{(b) Residual comparison under identical BA settings}} \\
        \midrule
        \multicolumn{2}{@{}l}{Residual change}
        & \multicolumn{2}{c}{$\Delta$ATE}
        & \multicolumn{2}{c@{}}{$\Delta$PSNR} \\
        \multicolumn{2}{@{}l}{$\mathbb{S}^{2}$ tangent $\to$ ERP pixel}
        & \multicolumn{2}{c}{$+21\%$}
        & \multicolumn{2}{c@{}}{$-1.8$~dB} \\
        \bottomrule
    \end{tabular*}
    }
    \caption{Ablations. (a) Means over all 24 OB3D sequences. (b) A separate comparison replaces the spherical tangent-space residual with a Euclidean ERP image-plane residual.}
    \label{tab:ablation_components}
\end{table}

For the backend, replacing the proposed global-map $\operatorname{Sim}(3)$ registration with direct alignment between adjacent feed-forward estimates causes the largest degradation across all metrics. This replacement increases $\mathrm{ATE}_{\mathrm{RMSE}}$ from $0.25$ to $0.48$ ($92.0\%$) and decreases PSNR and WS-PSNR by $3.75$~dB and $4.01$~dB, respectively. The result supports using the accumulated global map as the registration reference rather than only an adjacent feed-forward estimate. Finally, removing the global factor graph while retaining cross-window alignment increases $\mathrm{ATE}_{\mathrm{RMSE}}$ from $0.25$ to $0.31$ ($24.0\%$) and decreases PSNR and WS-PSNR by $0.97$~dB and $0.53$~dB, respectively. This result supports the contribution of global window-anchor optimization to reducing aligned trajectory error. Overall, the full model achieves the best aggregate performance across all five metrics.

Table~\ref{tab:ablation_components}(b) shows the advantage of $\mathbb{S}^2$ tangent-space residuals in BA. Switching to ERP pixel residuals increases ATE by $21\%$ and decreases PSNR by $1.8$~dB.

\section{Conclusion}

In this work, we presented PanoGS-SLAM for online camera tracking and globally consistent 3D Gaussian map reconstruction from unposed panoramic streams. The panoramic recurrent frontend combined feed-forward initialization, spherical bundle adjustment, and recurrent rendering feedback to refine camera poses and Gaussian representations within each window. The backend registered local submaps to the global Gaussian map using rendered depths and propagated pose and scale corrections through global $\mathrm{Sim}(3)$ factor graph optimization. Experiments on synthetic and real-world indoor and outdoor benchmarks showed consistent gains in camera tracking and novel-view synthesis. These results support combining local spherical refinement with global optimization of the Gaussian map.

\section*{Acknowledgments}

This work was supported by the National Natural Science Foundation of China (NSFC) under Grants 62401027, T2621006, 62231002, and 625B2014.

\bibliography{aaai2027}

\end{document}